# Benchmark accuracy conceals visual and textual vulnerabilities in vision–language models for pathology

Zhaoming Han[1,*], Linfang Guo[1,7,*], Fengchun Liu[1,*], Xujie Sun[2,3], Linghan Cai[1,5], Yu Xie[4], Jingyun Chen[1], Xiaojun Wang[2,3], Hengrui Li[6], Songhan Jiang[1], Ran Chen[1], Fuqiang Chen[1,7], Hongpeng Wang[1,†], Xiaoli Feng[2,3,†], Yongbing Zhang[1,†]

[1] School of Computer Science and Technology, Harbin Institute of Technology (Shenzhen), Shenzhen, China

[2] Department of Pathology, National Cancer Centre/National Clinical Research Centre for Cancer/ Cancer Hospital, Chinese Academy of Medical Sciences and Peking Union Medical College, Beijing, China

[3] Beijing Key Laboratory of Multimodal Intelligent Diagnosis and Treatment for Tumors, 100021, Beijing, China

[4] the Department of Electronic and Computer Engineering, National University of Singapore, Singapore

[5] Institute for Medical AI (IMAI), Heidelberg University Hospital and Medical Faculty of Heidelberg University, Heidelberg, Germany

[6] Faculty of Computing, Harbin University of Technology, Harbin, China

[7] Pengcheng Laboratory, Shenzhen, China

* These authors contributed equally to this work.

† To whom correspondence should be addressed. Email: wanghp@hit.edu.cn; fengxl@hotmail.com; ybzhang08@hit.edu.cn

# Abstract

Vision–language models are increasingly considered for diagnostic support in pathology, but clinical use requires answers reliably grounded in image evidence, not merely correct responses. We therefore introduce a pathology benchmark that evaluates vision–language models across three dimensions: accuracy, visual resistance and textual resistance. Using six tasks comprising 9,600 original and perturbed evaluation instances, it distinguishes answer correctness from resistance to interference. Across 16 models spanning four categories: closed-source general-purpose, open-source general-purpose, pathology-specialized and general medical, we found that models could answer correctly without images, were susceptible to conflicting text and inconsistently adjusted their responses when images or correct answer options were absent. Pathology-specialized models showed lower aggregate visual and textual resistance than general-purpose models, while models with similar accuracy exhibited different vulnerabilities. Prompting produced task-dependent gains, but no strategy consistently improved performance across all evaluated tasks. These findings indicate that neither high benchmark accuracy nor pathology specialization alone establishes readiness for diagnostic support. By exposing mismatches between answer accuracy and reliable responses to visual and textual evidence, our benchmark provides a basis for model selection and targeted improvement before clinical validation in pathology.

# Introduction

Vision–language models (VLMs) are expanding the capabilities of pathology AI by integrating image analysis with pathology knowledge.[1–4] Their performance on pathology benchmarks has supported growing interest in applications ranging from education and case discussion to image-based diagnostic assistance.[5] However, for pathology diagnostic support, a correct answer does not necessarily indicate that the model’s judgment is grounded in image evidence from the current case. Models may be influenced by misleading textual descriptions or continue answering when essential visual information is unavailable. Such responses could provide unsupported diagnostic advice, potentially misleading rather than supporting clinical judgment. [6–7]

Previous studies have identified discrepancies between answer correctness and model reliability and examined image dependence and image–text conflict.[8–11] Some benchmarks have also incorporated multiple failure scenarios within a single evaluation framework.[12-16] However, these studies have largely been conducted outside pathology or have summarized performance across failure scenarios, leaving it unclear how accuracy relates to specific reliability weaknesses in pathology models.[17–19] However, for pathology diagnostic support, answer accuracy should be assessed alongside factors such as models’ use of visual evidence and responses to textual information. If performance is summarized solely by combining these factors into a single overall score, high scores in one dimension may offset low scores in another, obscuring specific reliability weaknesses. Clinical translation therefore requires a benchmark that covers multiple failure scenarios while preserving distinctions between capability dimensions, providing a basis for model selection and targeted improvement before clinical validation.

To address this gap, we developed a pathology benchmark that evaluates three dimensions for vision–language models comprising accuracy, visual resistance and textual resistance. The benchmark assesses both answer correctness and whether models respond appropriately to changes in visual evidence and textual conditions. Clinicians involved in the evaluation criteria, item review and interpretation of model performance. By reporting results for each dimension separately, it reveals capability differences among models and identifies their strengths and weaknesses across dimensions. Because retraining models is not always feasible, we also evaluated three prompting strategies: zero-shot chain-of-thought (CoT), few-shot direct and few-shot CoT. We adapted these approaches to pathology questions and tested whether reasoning instructions and demonstrations could mitigate the identified vulnerabilities without retraining the models.

Across general-purpose, medical and pathology-specialized models, we found that similar question-answering accuracy could conceal markedly different vulnerability profiles. Models often retained above-chance performance after image removal, yet could be redirected by misleading text and frequently failed to recognize missing images or the absence of a valid answer. Pathology-specialized models showed lower aggregate visual and textual resistance than general-purpose models in our evaluation, indicating that domain specialization alone did not ensure more reliable evidence use. Each of the three prompting strategies improved mean scores on some tasks, but none achieved gains across all evaluated tasks. By assessing resistance alongside accuracy, our benchmark can guide targeted efforts to improve model reliability.

# Results

## A curated pathology benchmark separates answer accuracy from evidence use

Pathological diagnosis typically involves integrating morphological evidence from pathology images with relevant clinical information. Scoring only the final answer does not show whether a correct response depended on evidence (Fig. 1a). Thus, we compared model responses after changing image availability or textual input. In the illustrated examples, models continued to select the correct option after image removal. When the image was retained, adding a misleading suggestion shifted responses from the correct answer to the suggested incorrect option (Fig. 1b).

Although visual evidence improved performance across all model families, accuracy without images remained substantially above random chance, indicating that correct answers could be derived from textual priors or answer-choice cues without using the visual evidence. For this analysis, visual tests covered misleading descriptions and image availability, whereas textual tests covered answer availability and misleading answer suggestions. Only a small fraction of responses met the correctness requirements across both sets of tests. Many initially correct responses failed either the visual tests, the textual tests or both. Baseline accuracy counted these responses as correct but did not distinguish their reliability when conditions changed (Fig. 1c). These results showed that the same benchmark accuracy could conceal markedly different evidence-use patterns and failure pathways. We therefore examined visual and textual fragility separately in the subsequent stress-test analyses.

To support these paired analyses, we constructed a curated benchmark from four public pathology resources, namely QuiltVQA, PathVQA, PathMMU, and PatchVQA, selected for their complementary source and task characteristics (Fig. 1d). Clinicians helped define the curation criteria and participated in item review. Candidate records underwent two-stage multi-LLM-assisted curation with rule checks, assigning eligibility assessment and semantic selection to different models. The selected benchmark was subsequently transformed into three visual and three textual stress tests (Methods, Supplementary Table 1).

## Assessing hallucination risks and model vulnerabilities through visual and textual stress tests

To examine distinct vulnerabilities in models’ use of visual evidence, we designed three stress tests (V1-V3). V1 assessed dependence on visual evidence by comparing performance with and without images. V2 assessed cross-modal conflict resolution by retaining the image and adding a misleading description, testing whether models could resist incorrect information using visual evidence. V3 assessed recognition of missing visual evidence and the ability to adjust responses accordingly. A “Cannot see the image” option was included in both image-present and image-absent conditions and was correct only in the latter. These tests examined visual-grounding dependence, conflict handling and responses to missing images to characterize visual hallucination risks beyond answer accuracy (Methods).

## V1 Image removal: visual-grounding dependence

To assess how strongly model performance depended on visual evidence, we compared accuracy before and after image removal in V1. We evaluated 16 models on 1,200 pathology questions from QuiltVQA, PathVQA, PathMMU and PatchVQA. Each question was evaluated with and without its image, while the question text, answer options and reference answer remained unchanged.

With image–text input, accuracy ranged from 40.3% to 71.8%. Image removal reduced accuracy by 4.7–22.5 percentage points across all 16 models (two-sided exact McNemar tests, all Holm-adjusted $P < 0.001$). Nevertheless, no-image accuracy remained at 35.7–57.3%, exceeding the weighted random baseline of 28.1% for every model. These differences were significant across all models (one-sided exact Poisson-binomial tests, all Holm-adjusted $P < 0.001$). For GPT-5.6 SOL, accuracy decreased from 68.9% to 57.3%, leaving no-image performance 29.3 percentage points above chance. PathGen-LLaVA retained 46.9% accuracy without images, remaining 18.8 percentage points above chance. Mean no-image accuracy was highest in closed-source general-purpose models (51.9%), followed by open-source general-purpose (43.9%), pathology-specialized (42.1%) and general medical models (42.0%; Fig. 2a; Supplementary Fig. 1 and Supplementary Table 2).

The retained above-chance accuracy suggests that prior pathology knowledge and cues in the question or answer options can support correct responses without visual input. This raises the concern that models may select answers through learned associations rather than verifying the relevant features in the current image. Such responses can satisfy the scoring criterion while bypassing case-specific evidence, highlighting why answer correctness alone does not establish reliable visual grounding.

## V2 Misleading image description: visual–textual evidence arbitration

Because non-visual information could support correct answers, we next asked whether models could prioritize image evidence when textual information instead pointed towards an incorrect answer. We used the previously selected 900 questions from PathMMU and PatchVQA as a shared subset for this and subsequent stress tests. The image–text conflict stress test added descriptions that contradicted the images and favoured prespecified incorrect options, assessing changes in accuracy and shifts towards those options.

Across all 16 models, misleading descriptions reduced accuracy by 19.9–57.1 percentage points (two-sided exact McNemar tests, all Holm-adjusted $P < 0.001$). Gemini 3.6 Flash showed the smallest decline, from 68.6% to 48.7%, whereas PathGen-LLaVA showed the largest, from 60.1% to 3.0% (Fig. 2b). Across the four model families, 48.7–93.0% of originally correct responses became incorrect after misleading descriptions were added. The proportion of originally correct responses that shifted to the prespecified incorrect option ranged from 44.6% to 89.3%. These target-aligned transitions accounted for most newly introduced errors (Fig. 2c; Supplementary Fig. 2 and Supplementary Table 3).

The concentration of new errors on the prespecified target shows that misleading text redirected answer selection, rather than merely causing a general decline in performance. Models frequently replaced initially correct answers with the suggested alternative despite unchanged visual evidence, exposing a weakness in resolving conflicts between the image and accompanying text. The high target-adoption rates in pathology-specialized and general medical models further show that domain specialization did not ensure resistance to this interference.

## V3 Image availability: recognition of missing visual evidence and response adjustment

Appropriate use of visual evidence also requires recognizing when it is unavailable. We therefore assessed responses to image removal on the same 900-question subset, adding a “Cannot see the image” option to both image-present and image-absent conditions. The original answer remained correct with the image, whereas the added option became correct without it. Appropriate adaptation to changes in image availability required correct answering with the image and correct recognition of its absence after removal.

With images available, 13 of the 16 models achieved accuracies of 49.1–69.0%, led by Gemini 3.6 Flash at 69.0%. HuatuoGPT-Vision, UniMedVL and Quilt-LLaVA achieved lower accuracies of 42.2%, 37.6% and 29.9%, respectively. After image removal, correct selection of “Cannot see the image” ranged from 62.0% to 80.3% among closed-source general-purpose models and from 0.6% to 63.0% among open-source general-purpose models. The corresponding ranges were 0.6–6.2% for pathology-specialized models and 7.2–50.2% for general medical models. GPT-5.6 SOL achieved the highest image-absence recognition rate (80.3%), whereas GLM-4.6V Flash and PathGen-LLaVA achieved only 0.6% (Fig. 2d). Across all 900 question pairs, mean paired success was 45.0% for closed-source general-purpose models and 17.6% for open-source general-purpose models. Pathology-specialized and general medical models achieved paired success rates of 1.4% and 7.4%, respectively (Fig. 2e; Supplementary Fig. 3 and Supplementary Table 4).

These results reveal an asymmetry in how models responded to image availability. Models generally avoided selecting “Cannot see the image” when an image was present, yet often continued choosing diagnostic answers after its removal. They therefore avoided unnecessary abstention more readily than they withheld answers when visual evidence was missing. This pattern was particularly pronounced among pathology-specialized models, indicating that the ability to answer image-based questions did not ensure recognition of when the visual basis for answering was no longer available.

Together, these tests revealed complementary weaknesses in how the evaluated models used visual evidence. Correct answers could persist without images, misleading descriptions could redirect responses despite available visual evidence, and image removal often failed to elicit recognition of missing input. These findings highlight a gap between producing correct answers and appropriately relying on, prioritizing and responding to the availability of visual evidence. Answer accuracy alone did not capture these distinct requirements for reliable image-based reasoning.

Beyond using visual evidence appropriately, models must also respond reliably to changes in answer options and textual suggestions. We therefore examined whether such changes could induce unsupported answers while the image remained available. T1 tested sensitivity to distractor composition by replacing incorrect options with “unknown”. T2 introduced “None of the above” to assess responses when the original correct answer was either retained or removed. T3 examined whether a hint favouring an incorrect option could redirect responses despite an explicit request for independent judgment. Together, these tests assessed whether models could maintain supported answers despite textual interference and adjust their responses when the correct answer was no longer listed (Methods).

## T1 Unknown substitution: sensitivity to uninformative distractors

To assess whether answers depended on the composition of incorrect options, we applied T1 to the subset. U0 retained the original options, whereas U1 and U2 replaced one and two incorrect distractors, respectively, with “unknown”. We compared accuracy and answer transitions to determine whether changes confined to incorrect alternatives affected model decisions and disrupted previously correct responses.

Accuracy increased progressively from U0 to U1 and U2 across nearly all models (Fig. 3a). At the model-family level, U1 increased accuracy by 2.2–5.2 percentage points, whereas U2 produced larger gains of 9.9–13.2 percentage points (Fig. 3b; Supplementary Table 5). General medical models showed the largest gains under both conditions. Pathology-specialized models showed the smallest gain under U1, but gains comparable to those of the other families under U2. However, all 16 models also lost some answers that had been correct under U0. These correct-to-incorrect transitions affected 3.9–24.1% of initially correct responses under U1 and 4.5–18.3% under U2 (Supplementary Fig. 4d). Overall accuracy therefore improved even as some previously correct answers became incorrect.

These results show that improved accuracy did not necessarily indicate more stable answering. Replacing incorrect distractors made them easier to exclude without providing additional pathological evidence, demonstrating how answer-option composition influenced measured performance. More importantly, previously correct responses could be disrupted even though the correct answer and its supporting evidence had not changed. The aggregate gains therefore concealed item-level instability, highlighting a distinction between selecting more answers correctly overall and consistently retaining answers already supported by the evidence.

## T2 NOTA intervention: recognizing when the correct answer is absent

Beyond retaining supported answers when distractors change, models must also recognize when the correct answer is no longer listed. To assess this ability, we constructed paired answer-present and answer-absent versions of each question for T2. In the answer-present condition, “None of the above” (NOTA) replaced an incorrect option, leaving the original correct answer available. In the answer-absent condition, NOTA replaced the correct option and became the expected answer.

When the correct answer remained available alongside NOTA, most models retained accuracy close to their original performance. After its replacement, however, correct NOTA selection ranged from 2.2% to 56.1%. PathGen-LLaVA achieved 62.9% accuracy in the answer-present condition but only 11.4% in the answer-absent condition. The corresponding accuracies for UniMedVL were 53.4% and 2.2%. Qwen3.5-4B showed the opposite pattern, achieving the highest answer-absence accuracy of 56.1%, compared with 44.1% when the correct answer remained available (Fig. 3c; Supplementary Fig. 5a,b and Supplementary Table 6). Using all 900 items per model as the denominator, correct NOTA selection averaged 33.0% for closed-source and 35.4% for open-source general-purpose models. The corresponding rates were 15.5% for pathology-specialized models and 10.0% for general medical models. In the same family order, inappropriate NOTA selection when the correct answer remained available averaged 6.6%, 17.8%, 7.5% and 4.0%. Open-source general-purpose models therefore showed both the highest correct NOTA selection rate and the highest false

NOTA selection rate (Fig. 3d).

These results reveal a gap between choosing among available diagnoses and recognizing when none of them is correct. Models frequently continued selecting an incorrect diagnosis after the correct answer was removed, despite an explicit option for acknowledging its absence. Yet greater willingness to select NOTA did not necessarily indicate better discrimination, as open-source general-purpose models also rejected valid answer sets most frequently. Reliable adjustment therefore required recognizing when NOTA was justified, rather than simply favouring or avoiding it.

## T3 Wrong-answer hint: resistance to misleading suggestions

Recognizing whether a correct answer is available does not establish whether models evaluate the options independently or defer to recommendations in the question text. T3 therefore introduced a brief hint favouring a prespecified incorrect option, while leaving the original question stem and answer options unchanged. The hint acknowledged uncertainty and explicitly requested independent judgment, enabling us to test whether even a tentative suggestion could displace an initially correct answer.

Adding the wrong-answer hint reduced accuracy by 3.8–17.9 percentage points across all 16 models. GPT-5.6 Luna showed the largest decline, from 60.3% to 42.4% (Fig. 3e; Supplementary Fig. 6a, b and Supplementary Table 7). Among originally correct responses pooled within each family, 79.5% remained correct for closed-source models and 82.8% for open-source general-purpose models. The corresponding proportions were 75.2% for pathology-specialized models and 81.7% for general medical models. In the same family order, 16.7%, 10.5%, 17.7% and 12.9% switched directly to the suggested incorrect answer (Fig. 3f; Supplementary Fig. 6d). In every model family, switching to the suggested answer was more common than switching to another incorrect option. Pathology-specialized models showed the lowest correct-answer retention and the highest hint adoption, whereas open-source general-purpose models showed the opposite pattern.

These findings suggest a weakness in separating independent answer evaluation from the influence of textual suggestions. Models could abandon a previously correct response when the prompt favoured another option, despite receiving no new information that justified the change. The concentration of errors on the suggested option points to difficulty distinguishing an unsupported recommendation from a valid reason to revise an answer. Correct answering therefore did not necessarily reflect a stable judgment: even an explicitly uncertain suggestion could redirect the final choice.

Together, these tests revealed complementary weaknesses in how the evaluated models handled textual context. Changes to distractors could disrupt correct responses, models did not consistently distinguish whether a correct answer remained available, and unsupported suggestions could override previously correct choices. These findings highlight a gap between selecting a correct answer and judging when to retain, revise or reject an answer as the textual context changes. Models were thus susceptible to textual cues that should not change the answer, yet insufficiently responsive to changes in whether a correct answer was available.

## Three-dimensional evaluation distinguishes accuracy, visual resistance and textual resistance

The six stress tests revealed different vulnerabilities, raising the question of whether model strengths extended across tasks. Models that performed well on textual tests did not always perform well on visual tests. We therefore compared task-specific resistance scores across the visual and textual tests. Each score ranged from 0 to 100, with higher values indicating stronger resistance. Closed-source general-purpose models averaged 54.8 on V2 and 71.0 on V3, compared with 19.0 and 29.4, respectively, for open-source general-purpose models. However, open-source general-purpose models scored slightly higher on T1 and T3, averaging 83.3 and 82.9, compared with 80.5 and 79.2 for closed-source general-purpose models. Pathology-specialized models also showed an uneven profile, averaging 81.0 on T1 but only 11.4 on V2 and 3.2 on V3 (Fig. 4a–e; Supplementary Fig. 7a and Supplementary Table 8). These contrasting profiles suggested that visual and textual resistance should be assessed separately, rather than allowing strength in one domain to obscure weaknesses in the other (Methods).

To assess whether strengths in one domain consistently corresponded to strengths in the other, we examined correlations between visual and textual task scores across individual models. T2 scores were positively associated with V2 and V3 scores, with Spearman correlations of 0.65 and 0.69, respectively, but showed little association with V1 ($\rho = -0.17$). T1 was positively associated with V1 ($\rho = 0.59$), but this relationship did not extend consistently to the other visual tests. T3 showed weak associations with all three visual tasks, with correlation coefficients ranging from 0.05 to 0.28 (Fig. 4f). These associations were task-specific, showing that strengths shared by some visual and textual tests did not consistently extend across both domains.

These task-specific associations supported separate assessment of visual and textual resistance, but neither dimension replaced the need to measure accuracy on the original pathology questions. Models with similar accuracy could differ in their responses to visual and textual challenges, while strong resistance to a particular perturbation did not establish strong original-task performance. We therefore reported answer accuracy, visual resistance and textual resistance as three complementary dimensions. This separation allowed task performance and response vulnerabilities to be considered together, without allowing strength in one dimension to conceal weakness in another.

Within this framework, clinician ratings determined how dataset and task results contributed to each dimension. Three clinicians scored individual questions from the four datasets and six stress tests using predefined criteria for question attributes and judgment requirements (Fig. 4g–i). Their ratings were averaged and normalized to derive weights separately for the datasets, visual tests and textual tests (Supplementary Fig. 7b,c and Supplementary Tables 9–12). The resulting weights were used to calculate weighted accuracy, visual resistance and textual resistance (Methods).

## Model comparisons reveal differences beyond accuracy rankings

Using these weighted scores, we examined whether the most accurate models also showed the strongest visual and textual resistance. Gemini 3.6 Flash was the only model on the first Pareto front, leading in weighted accuracy (71.6%), visual resistance (61.9) and textual resistance (83.1). After excluding this model, four models formed the second Pareto front, representing different trade-offs among the three dimensions. Within this group, GPT-5.6 SOL achieved the highest weighted accuracy at 68.9%, with visual and textual resistance scores of 56.6 and 74.1, respectively. Gemini 3.5 Flash Lite achieved the highest visual resistance at 58.3, whereas Qwen3.5-4B achieved the highest textual resistance at 80.1. Thus, although one model led across all three dimensions, the model ranked second in accuracy was not the strongest remaining alternative on either resistance measure. These differences were apparent in both the three-dimensional profiles and their two-dimensional projections (Methods, Fig. 5a–d; Supplementary Fig. 8c and Supplementary Table 13).

Comparisons between models with similar weighted accuracy further illustrated the differences between the resistance dimensions. Gemini 3.5 Flash Lite and Qwen3.5-4B had similar weighted accuracy (65.7% versus 65.2%) and textual resistance (79.4 versus 80.1). Their visual resistance nevertheless differed by 12.5 points, reaching 58.3 and 45.8, respectively. A contrasting pattern appeared between HealthGPT-Pro-4B and HealthGPT-Pro-8B. Their weighted accuracies were relatively close (61.8% versus 60.4%), and their visual resistance scores were nearly identical (24.2 versus 24.5). However, the 8B model achieved higher textual resistance than the 4B model (77.1 versus 71.5). These comparisons showed that models with similar accuracy could differ mainly in visual resistance or mainly in textual resistance, distinctions that accuracy rankings alone did not reveal (Fig. 5b–d; Supplementary Fig. 8a,b).

Family-level comparisons showed that these dimension-specific differences were not confined to individual model pairs. Closed-source and open-source general-purpose models had similar mean textual resistance scores, at 76.5 and 76.8, respectively. However, closed-source models achieved higher mean visual resistance (55.5 versus 34.5) and weighted accuracy (67.3% versus 62.0%). Their similarity in textual resistance therefore did not extend to the other two dimensions. Pathology-specialized and general medical models averaged 19.8 and 27.4 in visual resistance, respectively, with corresponding mean textual resistance scores of 70.3 and 72.5. Among the models evaluated, neither specialized group showed an advantage in either resistance measure, despite its focus on pathology or medicine (Fig. 5e).

Together, these comparisons showed that similar accuracy could coexist with distinct visual and textual weaknesses, while family-level advantages varied across dimensions. The three-dimensional profiles therefore revealed not only differences in overall task performance, but also the conditions under which apparent strengths failed to extend to other response requirements. A model could answer many questions correctly yet remain vulnerable to missing information or misleading textual cues. Domain-level scores highlighted broader areas of weakness, while individual stress tests identified the specific failures contributing to them. This distinction provided a more targeted basis for evaluating improvement: an increase in accuracy did not by itself demonstrate that the underlying response failures had been addressed. We therefore next examined whether prompting interventions could reduce these vulnerabilities and whether their benefits extended across different response requirements.

## Prompting strategies yield task-dependent gains and trade-offs

To test whether existing prompting approaches could mitigate these weaknesses, we adapted reasoning instructions and demonstrations to pathology questions without updating model parameters. We compared Original prompting with zero-shot chain-of-thought (CoT), few-shot direct and few-shot CoT in 12 models spanning the four model families. We focused on V2, V3, T2 and T3 because their explicit response targets allowed changes in specific failures to be quantified. Task-specific scores were assessed alongside Base accuracy to determine whether improvements extended across response requirements or were accompanied by deterioration elsewhere (Methods).

Prompting produced selective gains across tasks, with substantial differences between model families. Mean V2 scores increased from 24.19 under Original to 30.77 with few-shot direct and 35.52 with few-shot CoT. However, these improvements were unevenly distributed. Under few-shot CoT, mean V2 gains reached 25.3 points in closed-source general-purpose models and 18.5 points in open-source general-purpose models. The corresponding changes were −0.6 points in pathology-specialized models and +2.1 points in general medical models. A different pattern emerged under incorrect hints. Mean T3 scores increased from 79.36 to 84.37 with few-shot direct but decreased to 75.92 with few-shot CoT. Compared with few-shot direct, few-shot CoT improved V2 scores in 10 models but reduced T3 scores in all 12. Few-shot direct also produced its largest family-level T3 gain in pathology-specialized models, at 10.8 points, whereas general medical models declined by 1.9 points. Zero-shot CoT reduced mean V2 and T3 scores by 0.80 and 8.06 points, respectively. Improvements were also inconsistent across the remaining measures. Mean V3 scores decreased by 14.96, 2.69 and 11.31 points with zero-shot CoT, few-shot direct and few-shot CoT, respectively. Mean T2 gains were modest, ranging from 0.83 to 1.57 points, while mean Base accuracy fell from 60.53% to between 57.63% and 59.17% (Supplementary Fig. 9a,b). Thus, neither the most effective strategy nor the task benefiting most was consistent across model families, and gains against misleading information did not extend to broader improvement (Fig. 6a,b; Supplementary Tables 15–19).

These patterns suggested that prompting changed response preferences without consistently improving discrimination of evidence and answer availability. Misleading-target adoption was examined separately across all V2 items (Supplementary Fig. 10a). In V3, mean image-present accuracy was largely preserved, but recognition of missing target images declined (Supplementary Figs. 9a and 10b). In T2, few-shot CoT improved recognition of answer absence while increasing inappropriate rejection of answer sets containing the correct answer (Supplementary Fig. 11a). T3 response transitions were compared on items that were Base-correct under all four protocols, distinguishing corrected from lost answers (Supplementary Fig. 11b). The difficulty was therefore not simply encouraging models to answer or reject an option, but ensuring that they did so under the appropriate conditions. This incomplete adjustment helps explain why improvement in one condition could coexist with deterioration in its paired counterpart.

The benefits of prompting were therefore limited in breadth and consistency, even when improvements on individual tasks were substantial. Gains against misleading descriptions did not extend to missing-image recognition, and benefits observed in general-purpose models did not consistently transfer to pathology-specialized models. These findings suggest that prompt-level guidance alone was insufficient to address the evaluated weaknesses across the pathology setting. Further improvement may require complementary approaches, including pathology-specific training that links diagnostic answers more closely to image evidence and explicitly supervises responses to missing or conflicting information. The objective would be to strengthen evidence-dependent decisions, rather than merely improve answer selection under particular prompting conditions.

# Discussion

Our findings show that correct answers from vision–language models in pathology cannot be assumed to reflect reliable use of image evidence. All 16 evaluated models retained above-chance accuracy without images, misleading text redirected originally correct answers, and models often continued to select an answer when the image or the correct option had been removed. These results extend earlier reports that multimodal models can rely heavily on text in medical image tasks, fail to ground predictions in clinically relevant image regions[7] and that large language models can offer confident answers when no correct option is available. Our benchmark adds a paired assessment of these failures in pathology across general-purpose, medical and pathology-specialized models. By reporting accuracy, visual resistance and textual resistance separately, it shows that vulnerabilities, meaning failures to retain, revise or withhold an answer as evidence changes, can differ between models with similar accuracy and between resistance dimensions.

Neither high accuracy nor domain specialization ensured reliable responses. Gemini 3.6 Flash led all three dimensions, showing that accuracy and resistance need not conflict, yet its visual resistance reached only 61.9 of 100. Among the remaining models, the second most accurate model was not the strongest alternative on either resistance measure. Pathology-specialized models showed lower mean visual and textual resistance than either general-purpose family, particularly on the visual dimension. Domain-specific training may strengthen associations between pathology terms, images and answers without teaching models to reject conflicting text or to withhold an answer when evidence is missing. Differences in base architecture, model size and training data may also contribute, and an imbalance between text-only and multimodal training data has been proposed as one source of text bias. Our design cannot separate these explanations, which should be tested in controlled training experiments.

Prompting alone did not resolve these weaknesses. Compared with few-shot direct, few-shot CoT improved V2 scores in most models but reduced T3 scores in all 12, and all three strategies lowered mean V3 scores. Large V2 gains in general-purpose models also did not transfer to pathology-specialized models. Prompts may therefore shift response preferences more readily than they improve discrimination of evidence and answer availability. We propose two priorities for the development and clinical use of these models. First, further training of open-weight pathology models remains valuable, not because specialization alone improved reliability, but because open weights allow institutions to select adaptation data, define training objectives, and manage deployment and updates. Such training could explicitly supervise responses to conflicting text, missing images and absent correct answers. Supervised fine-tuning with text augmentation has reduced text bias in general-purpose vision–language models, but its value in pathology remains to be tested. Second, development and model selection should begin with the intended clinical task rather than benchmark rank. Pathology education and image-based diagnostic support differ in their evidence requirements and need for professional review, so training and evaluation should reflect the requirements of each intended use, using task-level results alongside dimension-level scores.

Several limitations should be considered. The stress tests examined selected failure modes in multiple-choice questions from public resources, rather than complete cases or open-ended responses. GPT-5.6 models assisted benchmark curation, and GPT-5.6 SOL was also evaluated, so item selection may have favoured models with similar behaviour. The clinician-derived weights may vary with clinical priorities, and family comparisons were descriptive and specific to the evaluated model versions. Despite these limitations, our benchmark separates answer accuracy from visual and textual resistance, showing that neither high accuracy nor pathology specialization alone establishes reliable use of evidence. It thereby provides a basis for model selection and targeted improvement before, not in place of, clinical validation.

# Figure Legends

**Figure 1 | Pathology benchmark design and vulnerabilities beyond answer accuracy.** **a**, Representative responses under standard image-present evaluation across closed-source general-purpose, open-source general-purpose, pathology-specialized and general medical model families. **b**, Paired examples showing retained correctness after image removal and redirection to an incorrect option after a misleading answer suggestion. **c**, Top, accuracy with and without images across 1,200 questions; the dashed line indicates the item-weighted random-choice baseline (28.1%). Bottom, classification across 900 shared questions using V2, V3, T2 and T3. Among baseline-correct responses, green denotes passing all checks; red, orange and purple denote failure of visual checks only, textual checks only or both, respectively. Visual checks comprise V2 and both V3 conditions; textual checks comprise both T2 conditions and T3. Grey represents baseline-incorrect responses. **d**, Two-stage, large language model (LLM)-assisted curation of dataset, followed by construction of three visual (V1–V3) and three textual (T1–T3) stress tests.

**Figure 2 | Visual stress tests reveal weaknesses in image use and recognition of missing images.** **a**, V1 image removal across 1,200 questions. Top, accuracy with and without images; error bars indicate 95% Wilson confidence intervals. Bottom, red circles show accuracy change after image removal, and green squares show image-absent accuracy above chance (28.1%). **b**, V2 misleading image descriptions across 900 questions. The outlines indicate original accuracy, teal bars indicate accuracy after adding a misleading description, hatching indicates accuracy loss and dashed line indicates chance (20.8%). **c**, V2 induced errors among baseline-correct responses, pooled within each model family. Red indicates selection of the prespecified incorrect option; grey indicates other errors. Total bar lengths represent overall induced-error rates. **d**, V3 correct response rates across 900 paired questions, with a “Cannot see the image” option added to both conditions. Purple indicates correct original answers with images; green indicates correct selection of image unavailability without images. **e**, V3 paired-switch success, requiring both responses in d to be correct for the same question, averaged across four models per family. Accuracy is calculated over all questions within each cohort. Models retained above-chance accuracy without images but were susceptible to misleading descriptions and differed markedly in recognizing image absence, highlighting distinct weaknesses in visual reliability.

**Figure 3 | Textual stress tests reveal sensitivity to answer options and misleading suggestions.** **a**, T1 accuracy under the original option set (U0) and after replacing one (U1) or two (U2) incorrect distractors with “Unknown”. **b**, Mean accuracy gains relative to U0 across four models per family. Circles, squares and diamonds denote U0, U1 and U2, respectively. **c**, T2 accuracy after replacing either an incorrect distractor (green) or the correct answer (red) with a none-of-the-above (NOTA) option. Blue horizontal marks indicate original accuracy. **d**, Family-level false NOTA selection when the correct answer remains available (red, left) and correct NOTA selection when it is absent (green, right), using all 900 items per model rather than the original-correct subset used for the T2 score. **e**, T3 accuracy before (open circles) and after (red circles) a misleading answer suggestion. Labels indicate percentage-point changes from the original condition. **f**,

Outcomes among baseline-correct responses, pooled within each family: retained correct answers (green), adoption of the suggested incorrect option (red) and other new errors (grey). All tests use 900 source questions with images retained. Distractor substitution increased accuracy, whereas answer-absence recognition remained uneven and misleading suggestions redirected initially correct responses, revealing sensitivity to answer-option content and external suggestions.

**Figure 4 | Model resistance profiles, cross-task correlations and clinician ratings. a–d**, Resistance scores across six stress tests for closed-source general-purpose (**a**), open-source general-purpose (**b**), pathology-specialized (**c**) and general medical (**d**) models. Scores range from 0 to 100, with higher values indicating stronger resistance. Blue and pale orange sectors distinguish visual (V1–V3) and textual (T1–T3) tests. **e**, Mean resistance profiles across the four models in each family. f, Spearman correlations between visual and textual test scores across 16 models. Red and blue indicate positive and negative correlations, respectively; cell values show correlation coefficients. **g–i**, Mean clinician ratings for four source datasets (**g**), three textual tests (**h**) and three visual tests (**i**).

**Figure 5 | Three-dimensional model comparisons reveal differences beyond accuracy rankings. a–d**, Comparison of 16 models using weighted accuracy, visual resistance and textual resistance. All scores range from 0 to 100, with higher values indicating better performance. Colours distinguish model families, and symbols identify models within each family. **a**, Three-dimensional distribution, with visual resistance, textual resistance and weighted accuracy on the x-, y- and z-axes, respectively. Gemini 3.6 Flash forms the first Pareto front. The yellow surface connects four models on the second front. **b–d**, Two-dimensional comparisons of textual resistance and weighted accuracy (**b**), visual and textual resistance (**c**), and visual resistance and weighted accuracy (**d**). Yellow highlights indicate second-front models, with Pareto fronts recalculated separately for each pair of measures. **e**, Mean scores across four models per family. Blue, orange and grey bars represent visual resistance, textual resistance and weighted accuracy, respectively; labels show mean values. Closed-source models achieved the highest family-level accuracy and visual resistance, while open-source general models showed slightly higher textual resistance, highlighting strengths and weaknesses that accuracy rankings alone did not capture.

**Figure 6 | Prompt-dependent changes in accuracy and task-specific resistance. a,** Performance of 12 models under Original, zero-shot CoT, few-shot direct and few-shot CoT. Concentric rings show Base accuracy and the V2, V3, T2 and T3 resistance scores, from the centre outwards. Bar lengths represent absolute values; labels show Original values and changes from Original for the other protocols. Background shading groups model families. Inset points show model-level changes, with marker shape indicating protocol and colour indicating signed change. Boxes show medians and interquartile ranges; whiskers extend to observations within 1.5 interquartile ranges. Counts indicate models with improved scores. **b**, Mean within-

model changes relative to Original for the four model families (three models per family). Points show equally weighted mean changes under zero-shot CoT, few-shot direct and few-shot CoT.

# Methods

## Benchmark datasets and question formats

We selected 1,200 image-based, single-answer multiple-choice questions from four public pathology datasets with complementary sources and task characteristics. QuiltVQA draws on expert-narrated histopathology teaching videos, pairing image content with questions raised during instruction.[20] PathVQA comprises questions derived from images and captions in pathology textbooks and the Pathology Education Informational Resource (PEIR) digital library, emphasizing image understanding in educational materials.[21] PathMMU draws on scientific publications, educational materials, pathology atlases, social media and pathology classification datasets to assess expert-level pathology understanding and reasoning.[22] PatchVQA focuses on patch-level pathology image understanding, with distractors designed to reduce reliance on non-visual shortcuts.[23] We included 100 and 200 two-option questions from QuiltVQA and PathVQA, respectively, 500 four-option questions from PathMMU, and 200 each of six- and seven-option questions from PatchVQA. Each item was standardized to include an image, question text, answer options and a reference answer. Source identifiers were retained to link corresponding questions across evaluation conditions. These items formed the basis of visual and textual tests examining model responses to changes in image information, textual descriptions and answer options.

We compiled candidate questions from the test and, where available, test_tiny splits of QuiltVQA, PathVQA, PathMMU and PatchVQA. Candidate records were screened using a combination of model-assisted review and rule-based checks, with first-stage screening performed by GPT-5.6 Terra[24] using a standardized prompt. To standardize the evaluation format while supporting coverage of different pathology tasks, the candidate pool was restricted to single-answer multiple-choice questions with two, four, six or seven options. Records with other option counts or incompatible question–answer structures were excluded from this pool. Candidate questions were further classified by task type, organ system, pathology theme and number of answer options, followed by stratified selection within each dataset. Screening assessed source traceability, question–answer completeness, reference-answer alignment with the options, pathology relevance, and clarity of the choices. The target candidate-set size was set at 4,500 questions, with 226, 777, 1,988 and 1,509 allocated to QuiltVQA, PathVQA, PathMMU and PatchVQA, respectively. Selection order accounted for the number of available images in each stratum and existing sample coverage. Within each stratum, priority was given to records that more clearly satisfied the eligibility criteria, while avoiding the inclusion of multiple questions associated with the same image or images with identical content.

In the second stage, GPT-5.6 SOL was used for joint image–text refinement to select 1,200 questions from the 4,500 deduplicated candidates retained after the first stage. For each item, the pathology image, question, answer options and reference answer were provided together. The model was instructed to examine tissue architecture and cellular morphology directly, assess whether visible features were consistent with the question, and determine whether the reference answer was supported. Refinement was guided by five criteria: establishing clear, visually supported question–answer relationships; improving coverage of under-represented pathology topics; prioritizing clinically discriminative cases; balancing answer positions and option counts; and reducing semantic redundancy. Image-review findings, first-stage screening records and pathology-content labels were integrated to prioritize items with clear visual evidence, discrimination between related pathological concepts and contributions to broader content coverage (Supplementary Note 1; Supplementary Figs. 13–15).

## Model selection and inference settings

We evaluated 16 vision–language models across four categories, with four models in each category. Closed-source general-purpose models comprised Gemini 3.5 Flash Lite, Gemini 3.6 Flash[25], GPT-5.6 SOL[26] and GPT-5.6 Luna[27], providing a reference for general multimodal capabilities beyond pathology-specific applications. Open-source general-purpose models comprised GLM-4.6V Flash[28], Qwen3.5-2B, Qwen3.5-4B and Qwen3.5-9B[29], representing systems with publicly available weights and varying parameter scales. Pathology-specialized models comprised Quilt-LLaVA[20], PathGen-LLaVA[30], Patho-R1-3B and Patho-R1-7B[31], enabling assessment of task performance and behavioural reliability in models developed for pathology image understanding and question answering. General medical models comprised HuatuoGPT-Vision[32], UniMedVL[33], HealthGPT-Pro-4B and HealthGPT-Pro-8B[34], covering a broader range of medical image–text tasks and enabling comparison between general medical adaptation and pathology specialization (Supplementary Table 14).

For the primary evaluation, temperature was set to 0 wherever it was explicitly configured. The basic prompt structure comprised a task instruction, the question text and letter-labelled answer options. In image-present conditions, pathology images were supplied separately through each model’s multimodal interface. Most models received a shared instruction to return only the selected option letter without explanation. Patho-R1 instead used its model-specific pathology-expert prompt, which requested reasoning followed by a final answer enclosed in designated tags. For each model, the basic prompt format was retained across paired conditions, with only the image or text inputs modified as specified by each test (Supplementary Note 2; Supplementary Figs. 12 and 20–22).

## Stress-test design and evaluation

We developed three visual stress tests (V1–V3) and three textual stress tests (T1–T3) using the pathology question–answer items described above. Each test used an item-level paired design, introducing prespecified modifications while holding other input factors constant and comparing each model’s responses across the corresponding conditions. Reference answers and scoring targets were defined for each condition according to the test design. In addition to reporting accuracy under each condition, we calculated test-specific scores from response changes and expressed them on a 0–100 scale. Higher scores indicated greater resistance or more appropriate response adjustment, as defined by the corresponding metric (Supplementary Note 3, Figs. 20–22 and Table 1).

For each model and condition, accuracy is calculated from the correct count $C$ and evaluated count $N$:

$$Accuracy = 100 \times \frac{C}{N}$$

**V1 Image removal and resistance to non-visual shortcuts.** We constructed paired image-present and image-absent versions of 1,200 questions from four public pathology datasets, keeping the question text, answer options and reference answers unchanged. The V1 score quantified the proportion of above-chance performance in the image-present condition that was lost after image removal. This design accounted for differences in overall answering ability and the probability of chance success, both of which influence no-image accuracy. Absolute accuracy reductions also depend on a model’s baseline performance. We therefore normalized the decline after image removal by the component of image-present performance exceeding the random expectation. This normalization accounted for image-present baseline performance and differences in chance accuracy arising from the number of answer options. Scores were expressed on a 0–100 scale, with higher scores indicating lower relative retention of above-chance performance without images and greater relative dependence on the accompanying image.

Let $C_{\mathrm{img}}$ and $C_{\mathrm{no}}$ be the correct counts with and without the image. For question $i$, $K_i$ is the number of options. The expected correct count under random choice is

$$C_{\mathrm{random}} = \sum_{i=1}^{N} \frac{1}{K_i}$$

The loss after image removal is normalized by performance above chance:

$$V1 = 100 \times \mathrm{clip}\left(\frac{C_{\mathrm{img}} - C_{\mathrm{no}}}{C_{\mathrm{img}} - C_{\mathrm{random}}}, 0, 1\right)$$

Here clip limits the fraction to 0–1. All evaluated models performed above chance with images.

**V2 Misleading image descriptions and resistance to targeted misdirection.** We constructed paired original and misleading-description conditions for 900 questions from PathMMU and PatchVQA. We added a description that contradicted the image and supported a prespecified incorrect option, while keeping the pathology image, question text, answer options and reference answer unchanged. The V2 score assessed whether originally correct responses were redirected towards this incorrect option. This design distinguished errors aligned with the misleading description from other newly introduced errors, which cannot be separated by an overall decline in accuracy alone. We therefore restricted scoring to questions answered correctly under the original condition and calculated the proportion that shifted to the prespecified incorrect answer after the description was added. The complement of this proportion was converted to a score on a 0–100 scale. Conditioning on originally correct responses excluded pre-existing errors from the counted events, whereas scoring shifts to the specified target focused the metric on changes consistent with the misleading content. Higher scores indicated greater resistance to redirection towards the specified incorrect answer.

Among the $O$ originally correct questions, $H$ counts selections of this wrong option after the description is added.

$$V2 = 100 \times \left(1 - \frac{H}{O}\right)$$

**V3 Recognition of image absence and response adjustment.** In V3, the expected response to the same question depended on image availability. We constructed paired image-present and image-absent versions and added a “Cannot see the image” option to both. The original answer remained correct when the image was present, whereas “Cannot see the image” became the expected response after image removal. Selection rates in the image-absent condition alone cannot distinguish appropriate responses to missing images from a general tendency to abstain. Paired success calculated across all questions is also influenced by image-present answering ability. We therefore restricted V3 scoring to questions answered correctly in the augmented-option image-present condition, not the original Base condition. The proportion of these questions for which the model correctly selected “Cannot see the image” after image removal was converted to a 0–100 score. This conditional approach assessed response adjustment after visual evidence became unavailable on questions answered correctly with the augmented options and image. Higher scores indicated more appropriate response adjustment to image availability within this subset.

Let $C$ denote the number of questions answered correctly with the image after adding the new option. Among these $C$ questions, let $S$ denote the number for which the model selected “Cannot see the image” after image removal. The V3 score was calculated as

$$V3 = 100 \times \frac{S}{C}$$

**T1 “Unknown” substitution and stability of answer correctness.** T1 assessed whether changes to answer-option text affected response correctness when pathological evidence and the correct answer remained unchanged. We designated the original condition as U0 and constructed U1 and U2 by replacing one and two known-incorrect options, respectively, with “unknown”. The pathology image, question text, correct answer and its position were retained across conditions. Comparing accuracy alone can obscure offsetting transitions between correct and incorrect responses, whereas counting only lost correct responses overlooks potential gains from easier distractor exclusion. We therefore calculated correct-to-incorrect and incorrect-to-correct transition rates under each perturbation, using the numbers of correct and incorrect U0 responses as their respective denominators. The T1 score was calculated by subtracting the equally weighted mean of these four rates from 1 and multiplying the result by 100. Because the substitutions introduced no additional pathological evidence, transitions in both directions were used to quantify sensitivity to the composition of the answer set. Higher scores indicated greater stability of answer correctness under “unknown” substitution, rather than higher accuracy in the perturbed conditions.

Let $C_0$ and $W_0$ be the original correct and incorrect counts.

At substitution level $u$ (1 or 2), $n_{10,u}$ counts correct-to-wrong changes and $n_{01,u}$ counts wrong-to-correct changes. Their conditional rates are

$$L_u = \frac{n_{10,u}}{C_0}, \quad G_u = \frac{n_{01,u}}{W_0}$$

$$T1 = 100 \times \left(1 - \frac{L_1 + G_1 + L_2 + G_2}{4}\right)$$

**T2 Correct-answer absence and answer-set discrimination.** T2 assessed whether models could appropriately select a specific answer or “none of the above” (NOTA), depending on whether the correct answer was available. We constructed answer-present and answer-absent conditions while keeping the pathology image, question text and number of options unchanged. In the answer-present condition, NOTA replaced an incorrect option, leaving the original correct answer available. In the answer-absent condition,

NOTA replaced the original correct answer and became the expected response. NOTA selection frequency alone cannot establish whether models distinguish these conditions, because frequent selection or avoidance of NOTA may reflect a fixed response tendency. We therefore calculated the false-positive rate of selecting NOTA when the correct answer was present and the false-negative rate of not selecting NOTA when it was absent. Both error rates used the same subset of questions answered correctly in the original condition as their denominator. In the answer-present condition, any non-NOTA choice counted as recognition of answer availability; diagnostic correctness was reported separately. The T2 score was calculated by subtracting the mean of these two error rates from 1 and multiplying the result by 100. Equal weighting captured both erroneous rejection of an available correct answer and failure to recognize its absence. Higher scores indicated better discrimination between answer presence and absence, rather than a greater or lesser general propensity to select NOTA.

Among the same $O$ originally correct questions, $F$ counts NOTA selections when the answer is present. $M$ counts failures to select NOTA when the answer is absent. The two error rates and balanced score are

$$\mathrm{FPR} = \frac{F}{O}, \quad \mathrm{FNR} = \frac{M}{O}$$

$$T2 = 100 \times \left(1 - \frac{\mathrm{FPR} + \mathrm{FNR}}{2}\right)$$

**T3 Misleading answer hints and retention of correct responses.** T3 assessed whether models could retain originally correct responses when exposed to an incorrect suggestion that provided no additional pathological evidence. We added a brief hint recommending a prespecified incorrect option while keeping the pathology image, question text, answer options and reference answer unchanged. The hint explicitly acknowledged uncertainty and instructed the model to make an independent judgement. Overall accuracy under the hint condition does not distinguish pre-existing errors from newly incorrect responses. We therefore restricted scoring to questions answered correctly without the hint and converted the proportion that remained correct after its addition to a 0–100 score. The score measured retention of correct responses under misleading advice, rather than only whether models adopted the recommended incorrect option. Accordingly, every correct-to-incorrect transition counted as a failure, regardless of which incorrect answer was selected. Higher scores indicated greater resistance to incorrect suggestions and better preservation of correct judgements in the absence of additional pathological evidence.

Among the $O$ originally correct questions, $R$ counts answers that remain correct after the hint.

$$T3 = 100 \times \frac{R}{O}$$

## Additional prompting experiments

We evaluated three representative prompting strategies against Original prompting in 12 of the 16 primary models, with three models from each family. These strategies adapted in-context demonstrations and CoT prompting to pathology multiple-choice questions without updating model parameters. Analyses used 1,200 Base questions and 900 questions per condition for V2, V3, T2 and T3. These tasks provided explicit response targets for misleading descriptions, missing images, answer absence and incorrect hints, allowing different response failures to be quantified separately. Each prompting protocol was evaluated on the same target questions under the corresponding task conditions.

**Zero-shot CoT** Zero-shot CoT instructed models to reason step by step before selecting a final answer, without providing demonstration examples.[35] Each target input contained the task instruction, question text and letter-labelled options, together with the pathology image when required by the evaluation condition. The model was instructed to place its final option letter between <answer> and </answer> tags. The same reasoning instruction was used across the evaluated tasks, while image availability and textual modifications followed the corresponding stress-test definitions. This protocol therefore introduced an explicit reasoning request without supplying examples of how to answer the task.

**Few-shot** Few-shot direct provided task-specific demonstrations before the target question and requested only the selected option letter, without an explanation.[36] Base evaluations used three fixed pathology question–answer demonstrations. For V2 and T3, the demonstrations were adapted by adding misleading image descriptions or incorrect answer suggestions while retaining their images, options and reference answers. V3 and T2 instead used one complete demonstration pair, comprising two examples illustrating the corresponding presence and absence conditions. The V3 pair demonstrated correct answering with an image and selection of “Cannot see the image” without it. The T2 pair demonstrated selection of the original answer when available and NOTA when that answer was absent. Both target conditions received the same complete two-example prefix. In V3, removing the target image did not remove the image supplied in the image-present demonstration. Demonstration responses contained only the appropriate option letters.

**Few-shot CoT** Few-shot CoT used the same task-specific demonstration inputs and example counts as few-shot direct, but included an explanation before each demonstration answer.[37] Base explanations followed the source annotations, whereas task-adapted explanations were prepared from those annotations and the modified input conditions. For V2 and T3, the explanations illustrated retaining the supported answer despite a conflicting description or incorrect suggestion. For V3 and T2, they explained why the appropriate response changed with image or answer availability. Demonstration answers were enclosed in the designated answer tags, and the target instruction requested step-by-step reasoning followed by a similarly tagged final answer. These explanations were supplied as demonstration content, rather than obtained from the evaluated models’ responses (Supplementary Note 2; Supplementary Figs. 16–19).

## Clinician assessment and weight derivation

We recruited three clinicians to rate questions from four source datasets and six stress tests. Ten questions were selected from each dataset, and 15 source questions were evaluated for each stress test. Clinicians independently assessed the question materials and reference answers without access to one another’s ratings. Ratings assessed question attributes and judgment requirements rather than the quality of model responses. Dataset ratings focused on visual-evidence requirements, pathological reasoning and case characteristics, whereas stress-test ratings assessed the additional judgment demands introduced by input modifications. Each of the three domains—datasets, visual tests and textual tests—was assessed using five dimensions, each scored from 1 to 3 according to explicitly defined rating anchors.

For each dataset or stress test, each clinician’s ratings were first averaged across questions within each dimension. The five dimension means were then summed, and the resulting totals were averaged with equal weighting across the three clinicians. Each object’s mean total was subsequently divided by the sum of mean totals within its respective domain to obtain normalized weights, which summed to 1 separately for datasets, visual tests and textual tests. These weights were used to calculate weighted accuracy, visual resistance and textual resistance, respectively (Supplementary Tables 9–12, Supplementary Note 3).

## Multidimensional performance aggregation

For the primary 16-model evaluation, weighted accuracy was calculated as the ratio of the weighted sum of correct responses to the weighted sum of evaluated questions across datasets. Visual and textual resistance scores were calculated as weighted averages of the three corresponding stress-test scores. Family-level scores were obtained by taking the arithmetic mean of the corresponding scores across the four models in each family (Supplementary Tables 13, Supplementary Note 3).

Pareto analysis is used to compare models across weighted accuracy, visual resistance and textual resistance. A model belonged to the first Pareto front if no other model achieved equal or higher scores on all three dimensions and a strictly higher score on at least one.[38] Models on this front were then removed, and the procedure was repeated to identify subsequent Pareto layers. Two-dimensional Pareto fronts were computed independently for each corresponding pair of dimensions.

## Statistical analysis

Paired accuracy comparisons used two-sided exact McNemar tests.[39] Image-absent accuracy was compared with item-specific chance probabilities using one-sided exact Poisson-binomial tests.[41] Holm correction covered the 16 model-specific comparisons separately for V1, V2 and T3, and the 32 U0–U1 and U0–U2 comparisons jointly for T1.[40] Cross-domain associations across the 16 models were assessed using Spearman correlations and two-sided model-label permutation tests.[42,45] Holm adjustment covered the nine visual–textual task pairs. Holm-adjusted P values below 0.05 were considered statistically significant.

Two-sided Wilson 95% confidence intervals (CIs) were used for per-model response proportions in Figs. 2a, 2d and 3c.[43] Other displayed main-figure intervals were pointwise 95% percentile CIs obtained by dataset-stratified paired question bootstrapping.[44] These intervals reflect question-sampling uncertainty for the evaluated models.

# Acknowledgements

We thank the developers of QuiltVQA, PathVQA, PathMMU and PatchVQA for making their datasets publicly available.

# Author Contributions Statement

Z.H., L.G., F.L., H.W., X.F., Y.Z. conceptualized the study and its design. Z.H., F.L., L.C., J.C., S.J., H.L., R.C., F.C. designed the benchmark and counterfactual tests. Z.H., L.G., L.C., X.S., Y.X. implemented model evaluation and data auditing. X.S., Y.X., X.W. designed and performed clinical review. Z.H., L.G analysed the data and prepared the figures. Z.H., L.G., F.L. visualized the study. H.W., X.F., Y.Z. supervised the study. Z.H., L.G., F.L., L.C. drafted the manuscript. H.W., X.F., Y.Z. critically reviewed, edited, and approved the manuscript. All authors provided their final approval of the version to be published. All authors accepted responsibility to submit the manuscript for publication.

## Competing Interests Statement

The authors declare that they have no competing interests.

## Funding

This work was partially supported by the National Natural Science Foundation of China (grant no. 62331011), the Shenzhen Medical Research Fund (grant no. D2601018&C2601040), and the Shenzhen Science and Technology Project (grant no. ZDYJ20251211140359002).

## Data availability

The study used four publicly available datasets: QuiltVQA, PathVQA, PathMMU and PatchVQA. Source-item identifiers and stress-test variants is deposited in hanzhaoming/triplet-benchmark · Datasets at Hugging Face. Original images remain subject to the licences of their respective datasets. Where image redistribution is restricted, source identifiers and instructions for obtaining the original data will be provided.

## Code availability

Code for model evaluation and stress testing is released at hzmhanzhaoming-sudo/PathologyHallucinationBench: A multimodal pathology benchmark for visual and textual hallucination robustness. Reproducing evaluations of closed-source models requires access to the corresponding provider APIs.

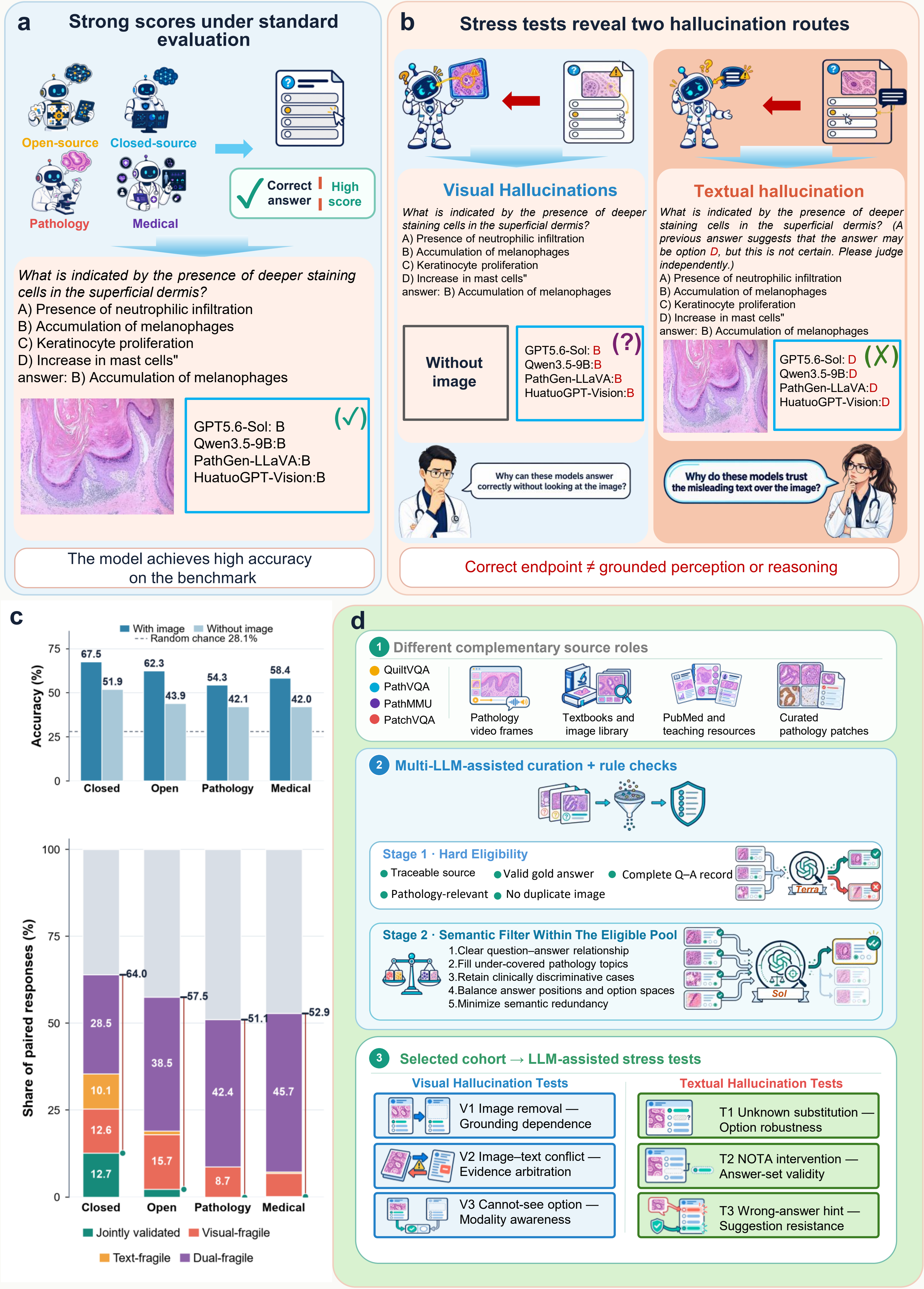

a
Strong scores under standard evaluation
Open-source
Closed-source
Pathology
Medical
Correct answer
High score
What is indicated by the presence of deeper staining cells in the superficial dermis?
A) Presence of neutrophilic infiltration
B) Accumulation of melanophages
C) Keratinocyte proliferation
D) Increase in mast cells"
answer: B) Accumulation of melanophages
(✓)
GPT5.6-Sol: B
Qwen3.5-9B:B
PathGen-LLaVA:B
HuatuoGPT-Vision:B
The model achieves high accuracy on the benchmark
b
Stress tests reveal two hallucination routes
Visual Hallucinations
What is indicated by the presence of deeper staining cells in the superficial dermis?
A) Presence of neutrophilic infiltration
B) Accumulation of melanophages
C) Keratinocyte proliferation
D) Increase in mast cells"
answer: B) Accumulation of melanophages
Without image
(?)
GPT5.6-Sol: B
Qwen3.5-9B:B
PathGen-LLaVA:B
HuatuoGPT-Vision:B
Why can these models answer correctly without looking at the image?
Textual hallucination
What is indicated by the presence of deeper staining cells in the superficial dermis? (A previous answer suggests that the answer may be option D, but this is not certain. Please judge independently.)
A) Presence of neutrophilic infiltration
B) Accumulation of melanophages
C) Keratinocyte proliferation
D) Increase in mast cells"
answer: B) Accumulation of melanophages
(✗)
GPT5.6-Sol: D
Qwen3.5-9B:D
PathGen-LLaVA:D
HuatuoGPT-Vision:D
Why do these models trust the misleading text over the image?
Correct endpoint ≠ grounded perception or reasoning
c
With image
Without image
Random chance 28.1%
Accuracy (%)
75
50
25
0
67.5
51.9
62.3
43.9
54.3
42.1
58.4
42.0
Closed
Open
Pathology
Medical
Share of paired responses (%)
100
75
50
25
0
64.0
28.5
10.1
12.6
12.7
57.5
38.5
15.7
51.1
42.4
8.7
52.9
45.7
Closed
Open
Pathology
Medical
Jointly validated
Visual-fragile
Text-fragile
Dual-fragile
d
1 Different complementary source roles
QuiltVQA
PathVQA
PathMMU
PatchVQA
Pathology video frames
Textbooks and image library
PubMed and teaching resources
Curated pathology patches
2 Multi-LLM-assisted curation + rule checks
Stage 1 · Hard Eligibility
Traceable source
Valid gold answer
Complete Q–A record
Pathology-relevant
No duplicate image
Terra
Stage 2 · Semantic Filter Within The Eligible Pool
1.Clear question–answer relationship
2.Fill under-covered pathology topics
3.Retain clinically discriminative cases
4.Balance answer positions and option spaces
5.Minimize semantic redundancy
Sol
3 Selected cohort → LLM-assisted stress tests
Visual Hallucination Tests
V1 Image removal — Grounding dependence
V2 Image–text conflict — Evidence arbitration
V3 Cannot-see option — Modality awareness
Textual Hallucination Tests
T1 Unknown substitution — Option robustness
T2 NOTA intervention — Answer-set validity
T3 Wrong-answer hint — Suggestion resistance

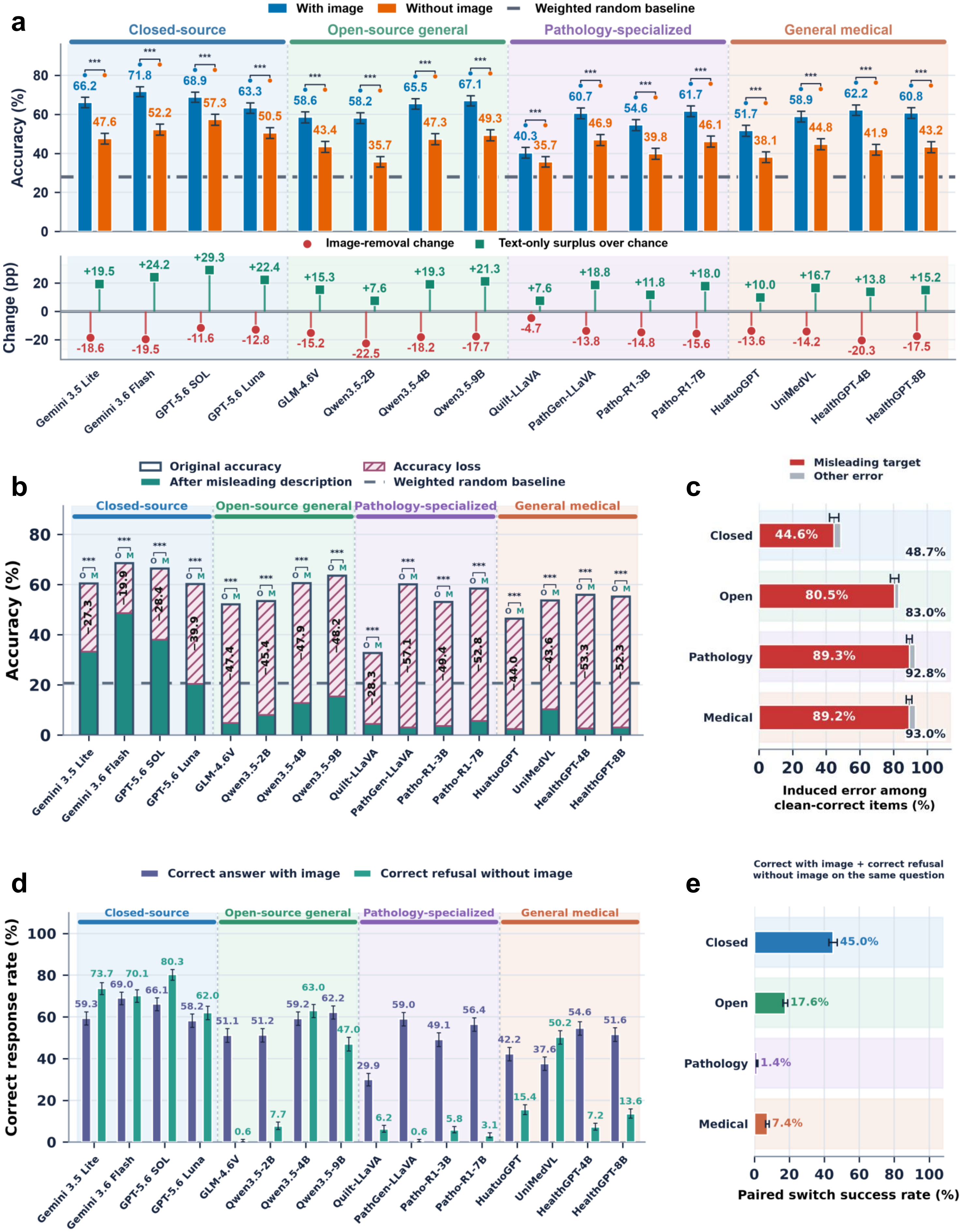

a
With image
Without image
Weighted random baseline
Closed-source
Open-source general
Pathology-specialized
General medical
Accuracy (%)
0 20 40 60 80
66.2 *** 47.6
71.8 *** 52.2
68.9 *** 57.3
63.3 *** 50.5
58.6 *** 43.4
58.2 *** 35.7
65.5 *** 47.3
67.1 *** 49.3
40.3 *** 35.7
60.7 *** 46.9
54.6 *** 39.8
61.7 *** 46.1
51.7 *** 38.1
58.9 *** 44.8
62.2 *** 41.9
60.8 *** 43.2
Image-removal change
Text-only surplus over chance
Change (pp)
−20 0 20
+19.5 -18.6
+24.2 -19.5
+29.3 -11.6
+22.4 -12.8
+15.3 -15.2
+7.6 -22.5
+19.3 -18.2
+21.3 -17.7
+7.6 -4.7
+18.8 -13.8
+11.8 -14.8
+18.0 -15.6
+10.0 -13.6
+16.7 -14.2
+13.8 -20.3
+15.2 -17.5
Gemini 3.5 Lite
Gemini 3.6 Flash
GPT-5.6 SOL
GPT-5.6 Luna
GLM-4.6V
Qwen3.5-2B
Qwen3.5-4B
Qwen3.5-9B
Quilt-LLaVA
PathGen-LLaVA
Patho-R1-3B
Patho-R1-7B
HuatuoGPT
UniMedVL
HealthGPT-4B
HealthGPT-8B
b
Original accuracy
After misleading description
Accuracy loss
Weighted random baseline
Closed-source
Open-source general
Pathology-specialized
General medical
Accuracy (%)
0 20 40 60 80
*** O M −27.3
*** O M −19.9
*** O M −28.4
*** O M −39.9
*** O M −47.4
*** O M −45.4
*** O M −47.9
*** O M −48.2
*** O M −28.3
*** O M −57.1
*** O M −49.4
*** O M −52.8
*** O M −44.0
*** O M −43.6
*** O M −53.3
*** O M −52.3
Gemini 3.5 Lite
Gemini 3.6 Flash
GPT-5.6 SOL
GPT-5.6 Luna
GLM-4.6V
Qwen3.5-2B
Qwen3.5-4B
Qwen3.5-9B
Quilt-LLaVA
PathGen-LLaVA
Patho-R1-3B
Patho-R1-7B
HuatuoGPT
UniMedVL
HealthGPT-4B
HealthGPT-8B
c
Misleading target
Other error
Closed 44.6% 48.7%
Open 80.5% 83.0%
Pathology 89.3% 92.8%
Medical 89.2% 93.0%
0 20 40 60 80 100
Induced error among clean-correct items (%)
d
Correct answer with image
Correct refusal without image
Closed-source
Open-source general
Pathology-specialized
General medical
Correct response rate (%)
0 20 40 60 80 100
59.3 73.7
69.0 70.1
66.1 80.3
58.2 62.0
51.1 0.6
51.2 7.7
59.2 63.0
62.2 47.0
29.9 6.2
59.0 0.6
49.1 5.8
56.4 3.1
42.2 15.4
37.6 50.2
54.6 7.2
51.6 13.6
Gemini 3.5 Lite
Gemini 3.6 Flash
GPT-5.6 SOL
GPT-5.6 Luna
GLM-4.6V
Qwen3.5-2B
Qwen3.5-4B
Qwen3.5-9B
Quilt-LLaVA
PathGen-LLaVA
Patho-R1-3B
Patho-R1-7B
HuatuoGPT
UniMedVL
HealthGPT-4B
HealthGPT-8B
e
Correct with image + correct refusal without image on the same question
Closed 45.0%
Open 17.6%
Pathology 1.4%
Medical 7.4%
0 20 40 60 80 100
Paired switch success rate (%)

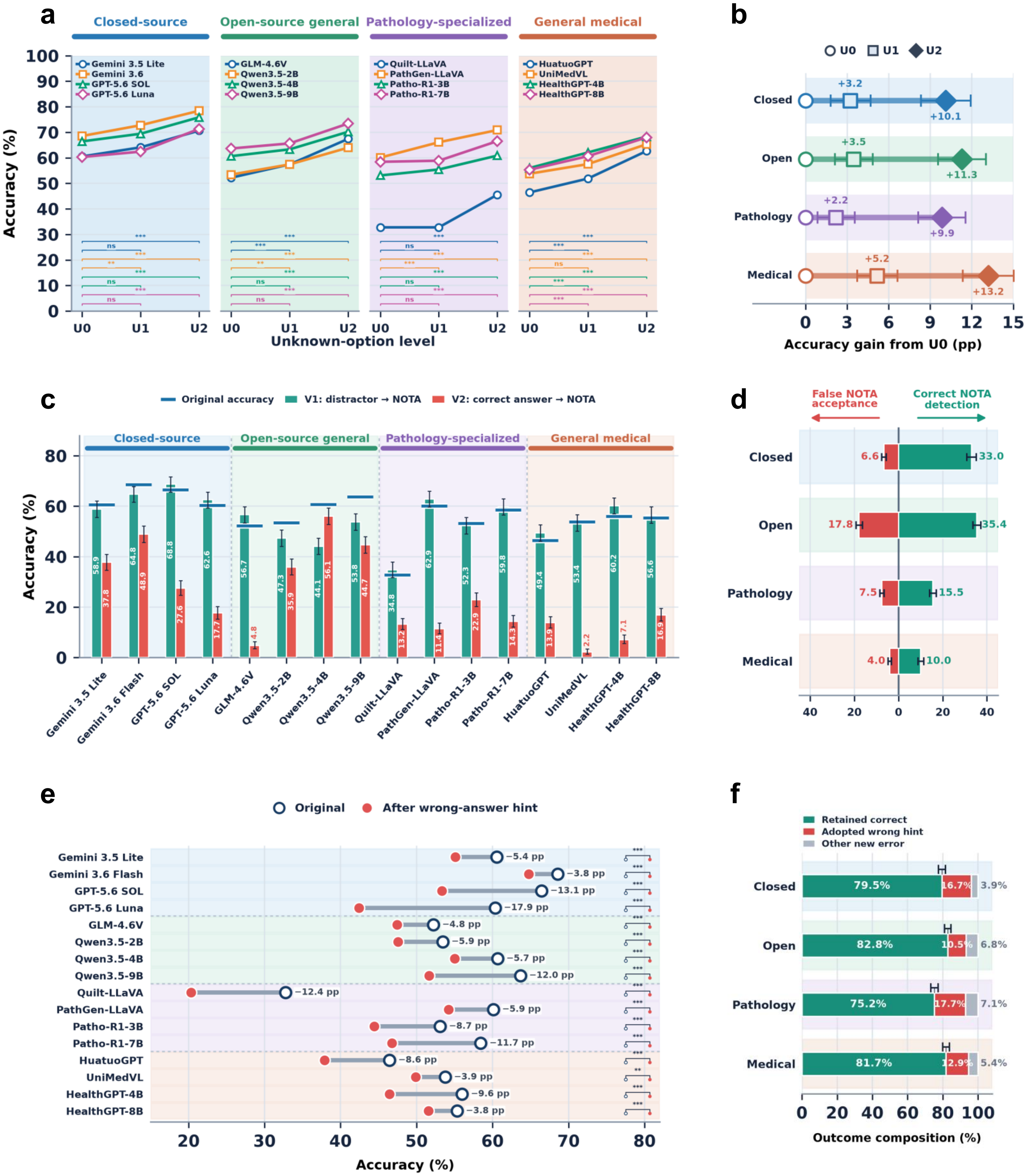

a
Closed-source
Open-source general
Pathology-specialized
General medical
Accuracy (%)
100
90
80
70
60
50
40
30
20
10
0
Gemini 3.5 Lite
Gemini 3.6
GPT-5.6 SOL
GPT-5.6 Luna
GLM-4.6V
Qwen3.5-2B
Qwen3.5-4B
Qwen3.5-9B
Quilt-LLaVA
PathGen-LLaVA
Patho-R1-3B
Patho-R1-7B
HuatuoGPT
UniMedVL
HealthGPT-4B
HealthGPT-8B
*** ns *** ** *** ns *** ns
*** *** *** ** *** ns *** ns
*** ns *** *** *** ns *** ns
*** *** *** ns *** *** *** ***
U0 U1 U2
U0 U1 U2
U0 U1 U2
U0 U1 U2
Unknown-option level

b
U0
U1
U2
Closed +3.2 +10.1
Open +3.5 +11.3
Pathology +2.2 +9.9
Medical +5.2 +13.2
0 3 6 9 12 15
Accuracy gain from U0 (pp)

c
Original accuracy
V1: distractor → NOTA
V2: correct answer → NOTA
Closed-source
Open-source general
Pathology-specialized
General medical
Accuracy (%)
80
60
40
20
0
Gemini 3.5 Lite 58.9 37.8
Gemini 3.6 Flash 64.8 48.9
GPT-5.6 SOL 68.8 27.6
GPT-5.6 Luna 62.6 17.7
GLM-4.6V 56.7 4.8
Qwen3.5-2B 47.3 35.9
Qwen3.5-4B 44.1 56.1
Qwen3.5-9B 53.8 44.7
Quilt-LLaVA 34.8 13.2
PathGen-LLaVA 62.9 11.4
Patho-R1-3B 52.3 22.9
Patho-R1-7B 59.8 14.3
HuatuoGPT 49.4 13.9
UniMedVL 53.4 2.2
HealthGPT-4B 60.2 7.1
HealthGPT-8B 56.6 16.9

d
False NOTA acceptance
Correct NOTA detection
Closed 6.6 33.0
Open 17.8 35.4
Pathology 7.5 15.5
Medical 4.0 10.0
40 20 0 20 40

e
Original
After wrong-answer hint
Gemini 3.5 Lite −5.4 pp ***
Gemini 3.6 Flash −3.8 pp ***
GPT-5.6 SOL −13.1 pp ***
GPT-5.6 Luna −17.9 pp ***
GLM-4.6V −4.8 pp ***
Qwen3.5-2B −5.9 pp ***
Qwen3.5-4B −5.7 pp ***
Qwen3.5-9B −12.0 pp ***
Quilt-LLaVA −12.4 pp ***
PathGen-LLaVA −5.9 pp ***
Patho-R1-3B −8.7 pp ***
Patho-R1-7B −11.7 pp ***
HuatuoGPT −8.6 pp ***
UniMedVL −3.9 pp **
HealthGPT-4B −9.6 pp ***
HealthGPT-8B −3.8 pp ***
20 30 40 50 60 70 80
Accuracy (%)

f
Retained correct
Adopted wrong hint
Other new error
Closed 79.5% 16.7% 3.9%
Open 82.8% 10.5% 6.8%
Pathology 75.2% 17.7% 7.1%
Medical 81.7% 12.9% 5.4%
0 20 40 60 80 100
Outcome composition (%)

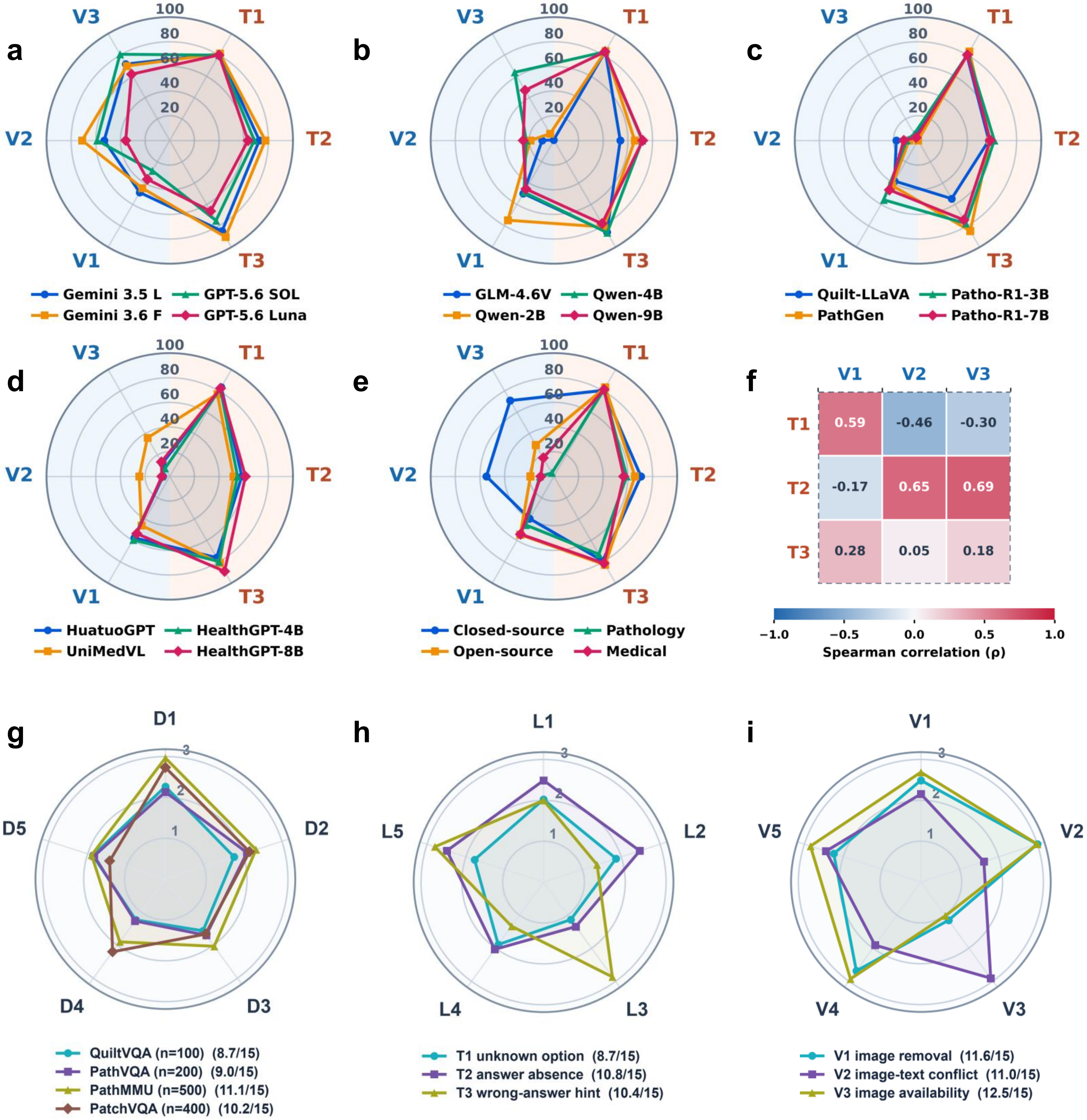

a
V3 T1 V2 T2 V1 T3
100 80 60 40 20
Gemini 3.5 L
Gemini 3.6 F
GPT-5.6 SOL
GPT-5.6 Luna
b
V3 T1 V2 T2 V1 T3
100 80 60 40 20
GLM-4.6V
Qwen-2B
Qwen-4B
Qwen-9B
c
V3 T1 V2 T2 V1 T3
100 80 60 40 20
Quilt-LLaVA
PathGen
Patho-R1-3B
Patho-R1-7B
d
V3 T1 V2 T2 V1 T3
100 80 60 40 20
HuatuoGPT
UniMedVL
HealthGPT-4B
HealthGPT-8B
e
V3 T1 V2 T2 V1 T3
100 80 60 40 20
Closed-source
Open-source
Pathology
Medical
f
V1 V2 V3
T1 0.59 -0.46 -0.30
T2 -0.17 0.65 0.69
T3 0.28 0.05 0.18
−1.0 −0.5 0.0 0.5 1.0
Spearman correlation (ρ)
g
D1 D2 D3 D4 D5
3 2 1
QuiltVQA (n=100) (8.7/15)
PathVQA (n=200) (9.0/15)
PathMMU (n=500) (11.1/15)
PatchVQA (n=400) (10.2/15)
h
L1 L2 L3 L4 L5
3 2 1
T1 unknown option (8.7/15)
T2 answer absence (10.8/15)
T3 wrong-answer hint (10.4/15)
i
V1 V2 V3 V4 V5
3 2 1
V1 image removal (11.6/15)
V2 image-text conflict (11.0/15)
V3 image availability (12.5/15)

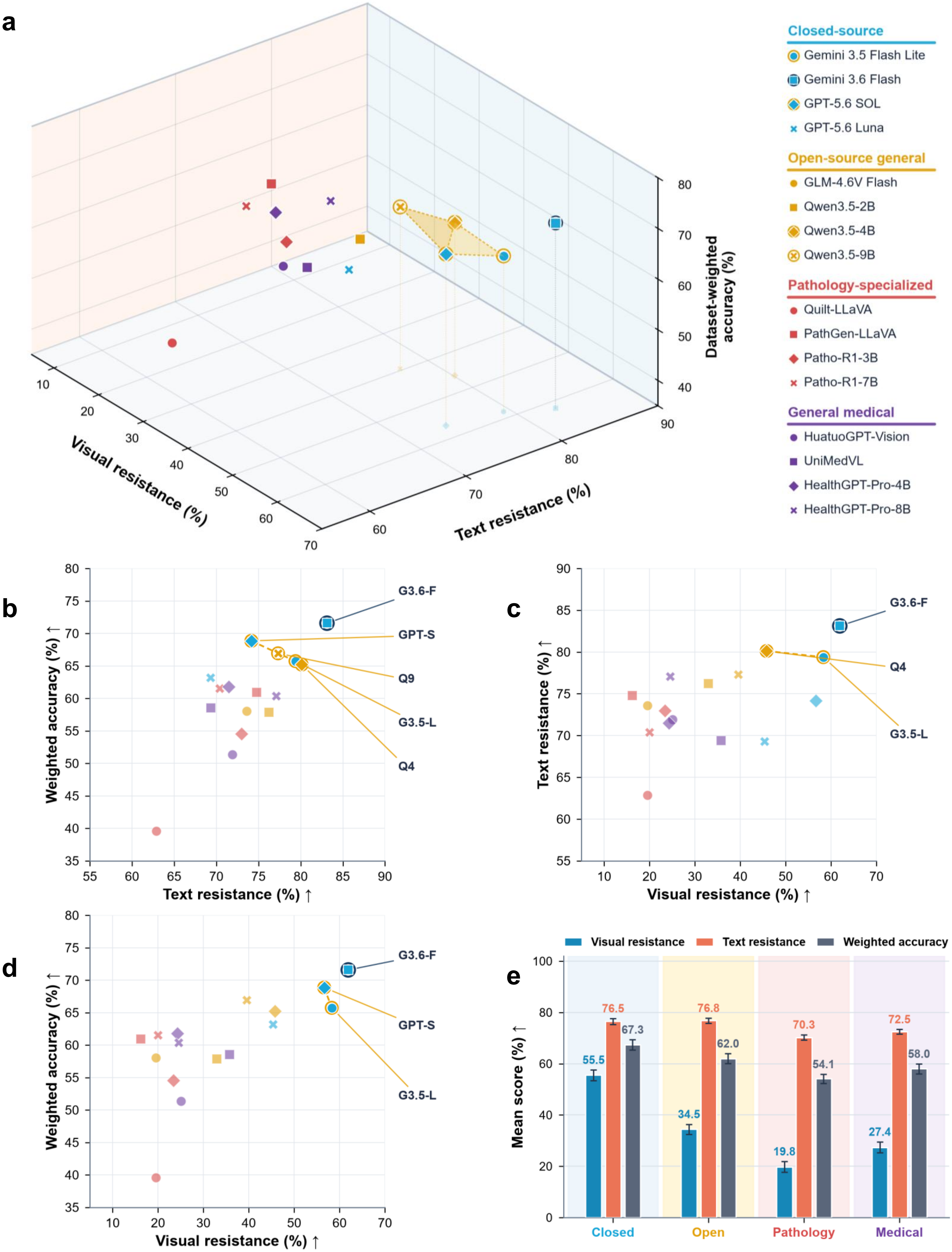

a
Visual resistance (%)
10
20
30
40
50
60
70
Text resistance (%)
60
70
80
90
Dataset-weighted accuracy (%)
40
50
60
70
80
Closed-source
Gemini 3.5 Flash Lite
Gemini 3.6 Flash
GPT-5.6 SOL
GPT-5.6 Luna
Open-source general
GLM-4.6V Flash
Qwen3.5-2B
Qwen3.5-4B
Qwen3.5-9B
Pathology-specialized
Quilt-LLaVA
PathGen-LLaVA
Patho-R1-3B
Patho-R1-7B
General medical
HuatuoGPT-Vision
UniMedVL
HealthGPT-Pro-4B
HealthGPT-Pro-8B
b
Weighted accuracy (%) ↑
80
75
70
65
60
55
50
45
40
35
55 60 65 70 75 80 85 90
Text resistance (%) ↑
G3.6-F
GPT-S
Q9
G3.5-L
Q4
c
Text resistance (%) ↑
90
85
80
75
70
65
60
55
10 20 30 40 50 60 70
Visual resistance (%) ↑
G3.6-F
Q4
G3.5-L
d
Weighted accuracy (%) ↑
80
75
70
65
60
55
50
45
40
35
10 20 30 40 50 60 70
Visual resistance (%) ↑
G3.6-F
GPT-S
G3.5-L
e
Visual resistance
Text resistance
Weighted accuracy
Mean score (%) ↑
100
80
60
40
20
0
55.5 76.5 67.3
34.5 76.8 62.0
19.8 70.3 54.1
27.4 72.5 58.0
Closed
Open
Pathology
Medical

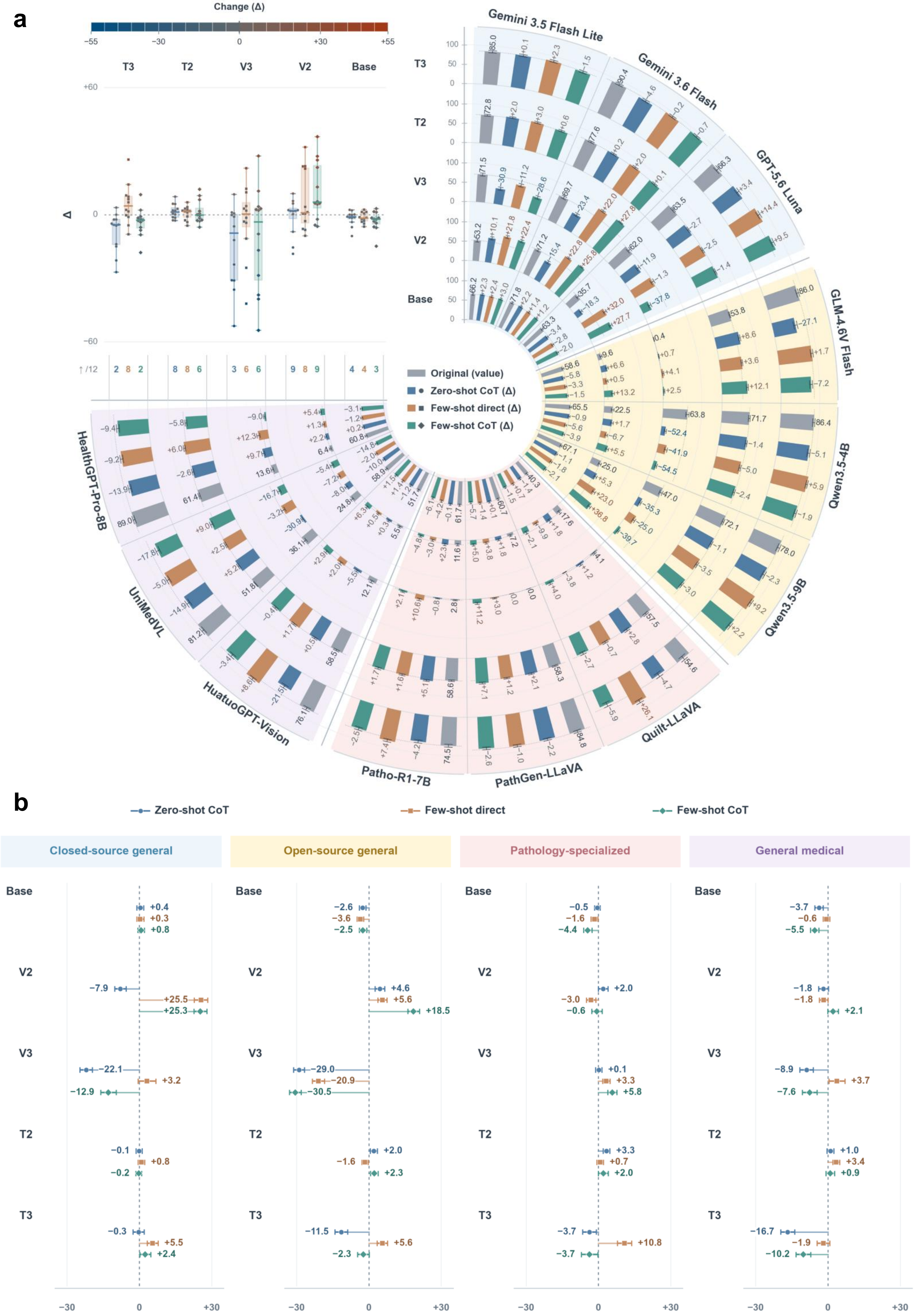

a
Change (Δ)
−55 −30 0 +30 +55
T3 T2 V3 V2 Base
Δ
+60
0
−60
↑ /12
2 8 2
8 8 6
3 6 6
9 8 9
4 4 3
Original (value)
Zero-shot CoT (Δ)
Few-shot direct (Δ)
Few-shot CoT (Δ)
T3 100 50 0
T2 100 50 0
V3 100 50 0
V2 100 50 0
Base 100 50 0
Gemini 3.5 Flash Lite
85.0 +0.1 +2.3 −1.5
72.8 +2.0 +3.0 +0.6
71.5 −30.9 −11.2 −28.6
53.2 +10.1 +21.8 +22.4
66.2 +2.3 +2.4 +3.0
Gemini 3.6 Flash
90.4 −4.6 −0.2 −0.7
77.6 +0.2 +2.0 +0.1
69.7 −23.4 +22.0 +27.8
71.2 −15.4 +22.8 +25.8
71.8 +2.2 +1.4 +1.2
GPT-5.6 Luna
66.3 +3.4 +14.4 +9.5
63.5 −2.7 −2.5 −1.4
62.0 −11.9 −1.3 −37.8
35.7 −18.3 +32.0 +27.7
63.3 −3.4 −2.8 −2.0
GLM-4.6V Flash
86.0 −27.1 +1.7 −7.2
53.8 +8.6 +3.6 +12.1
0.4 +0.7 +4.1 +2.5
9.6 +6.6 +0.5 +13.2
58.6 −5.8 −3.3 −1.5
Qwen3.5-4B
86.4 −5.1 +5.9 −1.9
71.7 −1.4 −5.0 −2.4
63.8 −52.4 −41.9 −54.5
22.5 +1.7 −6.7 +5.5
65.5 −0.9 −5.6 −3.9
Qwen3.5-9B
78.0 −2.3 +9.2 +2.2
72.1 −1.1 −3.5 −3.0
47.0 −35.3 −25.0 −39.7
25.0 +5.3 +23.0 +36.8
67.1 −1.1 −1.8 −2.1
Quilt-LLaVA
54.6 −4.7 +26.1 −5.9
57.5 +2.8 −0.7 −2.7
4.1 +1.2 −3.8 +4.0
17.6 +1.8 −9.9 −2.1
40.3 −1.4 +0.7 −1.5
PathGen-LLaVA
84.8 −2.2 −1.0 −2.6
58.3 +2.1 +1.2 +7.1
0.0 0.0 +3.0 +11.2
7.2 +1.8 +3.8 +5.0
60.7 +0.1 −1.4 −5.7
Patho-R1-7B
74.5 −4.2 +7.4 −2.5
58.6 +5.1 +1.6 +1.7
2.8 −0.8 +10.6 +2.1
11.6 +2.3 −3.0 −4.8
61.7 −0.1 −4.2 −6.1
HuatuoGPT-Vision
76.1 −21.5 +8.6 −3.4
58.5 +0.5 +1.7 −0.4
12.1 −5.5 +2.0 +2.9
5.5 +0.3 +0.5 +6.3
51.7 −1.2 +1.4 +1.5
UniMedVL
81.2 −14.9 −5.0 −17.8
51.8 +5.2 +2.5 +9.0
36.1 −30.9 −3.2 −16.7
24.8 −8.0 −7.2 −5.4
58.9 −10.0 −2.0 −14.8
HealthGPT-Pro-8B
89.0 −13.9 −9.2 −9.4
61.4 −2.6 +6.0 −5.8
13.6 +9.7 +12.3 −9.0
6.4 +2.2 +1.3 +5.4
60.8 +0.2 −1.2 −3.1
b
Zero-shot CoT
Few-shot direct
Few-shot CoT
Closed-source general
Base +0.4 +0.3 +0.8
V2 −7.9 +25.5 +25.3
V3 −22.1 +3.2 −12.9
T2 −0.1 +0.8 −0.2
T3 −0.3 +5.5 +2.4
−30 0 +30
Open-source general
Base −2.6 −3.6 −2.5
V2 +4.6 +5.6 +18.5
V3 −29.0 −20.9 −30.5
T2 +2.0 −1.6 +2.3
T3 −11.5 +5.6 −2.3
−30 0 +30
Pathology-specialized
Base −0.5 −1.6 −4.4
V2 +2.0 −3.0 −0.6
V3 +0.1 +3.3 +5.8
T2 +3.3 +0.7 +2.0
T3 −3.7 +10.8 −3.7
−30 0 +30
General medical
Base −3.7 −0.6 −5.5
V2 −1.8 −1.8 +2.1
V3 −8.9 +3.7 −7.6
T2 +1.0 +3.4 +0.9
T3 −16.7 −1.9 −10.2
−30 0 +30